\documentclass[conference]{IEEEtran}
\IEEEoverridecommandlockouts

\usepackage{amsmath,amssymb,amsfonts,amsthm}
\usepackage{graphicx}
\usepackage{booktabs}
\usepackage{array}
\usepackage{url}
\usepackage{cite}
\usepackage{xcolor}
\usepackage{soul}
\definecolor{reviewyellow}{RGB}{255,245,157}
\sethlcolor{reviewyellow}
\newif\ifshowreviewchanges
\showreviewchangesfalse
\newcommand{\reveq}[1]{\ifshowreviewchanges\colorbox{reviewyellow}{$\displaystyle #1$}\else#1\fi}

\graphicspath{{figures/}}
\newcommand{\ind}{\mathbf{1}}
\newtheorem{proposition}{Proposition}

\begin{document}

\title{Concentration Beyond Low-Price Opportunities:
Evidence and Mitigation of LLM Agent-Induced EV Charging Co-Starting}
\author{
    \IEEEauthorblockN{Yulin Song$^{a,b}$, Chenxi Sun$^{c}$, Jianwei Huang$^{a,b,c,*}$}
    \IEEEauthorblockA{$^a$ Shenzhen Loop Area Institute, Shenzhen, China}
    \IEEEauthorblockA{$^b$ School of Science and Engineering, The Chinese University of Hong Kong, Shenzhen, China}
    \IEEEauthorblockA{$^c$ Shenzhen Institute of Artificial Intelligence and Robotics for Society, Shenzhen, China}
    \IEEEauthorblockA{yulinsong@link.cuhk.edu.cn, \{sunchenxi, jianweihuang\}@cuhk.edu.cn}
    \thanks{$^*$Jianwei Huang is the corresponding author. He is also with the Shenzhen Key Laboratory of Crowd Intelligence Empowered Low-Carbon Energy Networks and the CSIJRI Joint Research Centre on Smart Energy Storage, School of Science and Engineering, the Chinese University of Hong Kong, Shenzhen, Guangdong 518172, P.R. China. He is also affiliated with the Shenzhen Loop Area Institute, Shenzhen, Guangdong 518038, P.R. China.
    
    This work is supported by the National Natural Science Foundation of China (Project 62271434), Shenzhen Key Laboratory of Crowd Intelligence Empowered Low-Carbon Energy Networks (No. ZDSYS20220606100601002), Shenzhen Loop Area Institute (Project FP202602), and Shenzhen Institute of Artificial Intelligence and Robotics for Society.}
}
\maketitle

\begin{abstract}
Electric-vehicle (EV) charging co-starting concentrates charging load within a short time interval. We examine whether large language model (LLM)-based scheduling agents amplify this concentration beyond co-starting driven by shared low prices. A replay of 312 tasks from four households shows that LLM agents increase co-starting. We find that one-shot selection and the order of input candidates for LLM agents affect their choices among equal-cost start times.
We therefore propose a two-stage method. First, households independently reorder the AI agent’s input candidates to disperse initial starts. Second, to meet tariff budgets and limits on new starts for each interval, a coordinator uses minimum-cost flow to handle tasks that compete for the same alternative intervals and identify the fewest proposal changes.
From the original sequential wait/start replay to the final schedules after independent shuffling and central adjustment, co-starting drops from 58.25\% to 11.99\% for Qwen and from 55.34\% to 16.41\% for Gemma.
Code is available at \url{https://github.com/SYLLABLE604/agent-induces-EV-costarting}.
\end{abstract}

\begin{IEEEkeywords}
Electric vehicle charging, large language models, Agent
\end{IEEEkeywords}

\section{Introduction}

The increasing adoption of electric vehicles (EVs) makes residential charging an important load for distribution networks~\cite{muratori2018}. Charging-start concentration occurs when many EVs begin charging within the same short interval, concentrating the associated increase in electricity demand. On feeders with limited spare capacity, simultaneous charging starts can overload transformers or cables~\cite{unterluggauer2022}.

Prior work has examined how common price signals can concentrate flexible demand~\cite{roozbehani2012,daneshzand2023} and has proposed broadcast, randomized, and hierarchical coordination for EV charging~\cite{turitsyn2010,gan2014,gonzalez2024}. Home-energy schedulers based on large language models (LLMs) are being developed to make task-level decisions from household constraints and price information~\cite{elmakroum2026}. These studies leave one open question: \textbf{\emph{In heterogeneous EV charging tasks, can LLM scheduling agents produce a higher co-start rate compared with low price-driven co-starting?}}

\begin{figure*}[!t]
\centering
\includegraphics[width=0.75\textwidth]{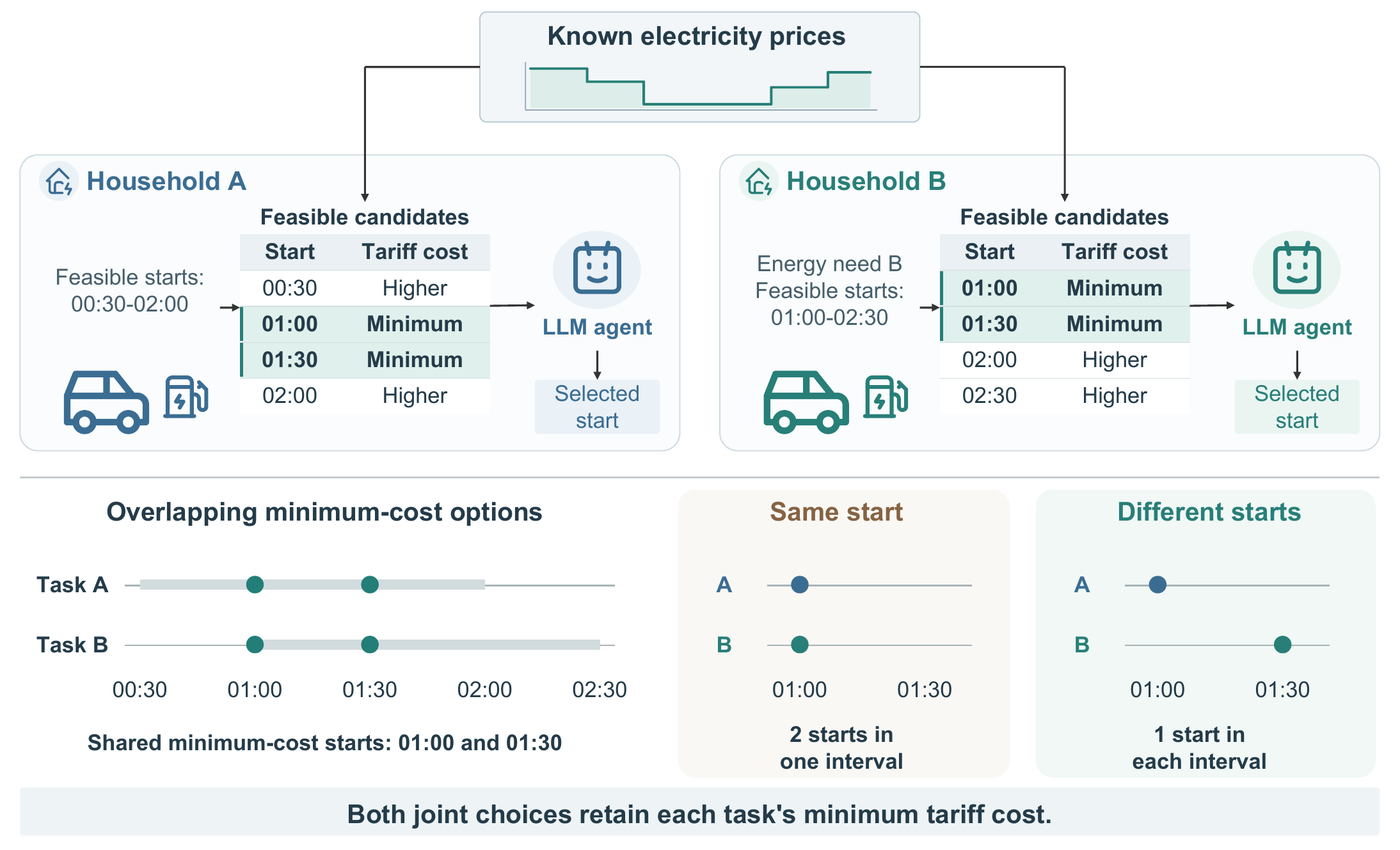}
\caption{Heterogeneous households provide their agents with charging tasks and candidate charging costs. Their minimum-cost start times can overlap; if the agents select the same time, newly connected charging power accumulates.}
\label{fig:scenario}
\end{figure*}

Figure~\ref{fig:scenario} illustrates why selection among minimum-cost starts matters. Two households with different charging tasks may each start at 01:00 or 01:30 at minimum cost. Choosing different starting times spreads their charging starts across intervals, whereas choosing 01:00 together concentrates those starts without changing either household’s tariff cost.

We find that agent choices produce a higher co-start rate than independent selection among the same minimum-cost starts. We call this \textbf{\emph{LLM agent-induced co-starting}}: excess concentration arising from agents’ shared choices among equal-cost options. Across 312 charging tasks from four households, independent selection among minimum-cost starts yields an expected co-start rate of 10.37\%, whereas common earliest-optimum selection yields 58.25\%. Qwen~\cite{qwen35model} and Gemma~\cite{gemma3report} closely follow the latter rule as shown in Table~\ref{tab:replay-policy}, even when all current and future candidate costs are available.

So our second question is: \textbf{\emph{How can we reduce co-starting while preserving as many original agent choices as possible?}}

This question presents two challenges. The first is to disperse the agents' own choices without directly overriding their decisions. We find that input candidate order affects which start an agent selects, so we use independent household orderings to disperse initial starts. The second is to coordinate the remaining conflicts while satisfying individual tariff-cost budgets and interval start limits with the fewest plan changes. Because tasks compete for alternative intervals, the coordinator must plan these changes jointly. We represent this minimum-change assignment as a task--interval network and solve it exactly by min-cost flow.

This paper makes two contributions:
\begin{enumerate}
\item \textbf{Evidence that LLM agents increase co-starting beyond shared low-price opportunities.} In the replay, Qwen and Gemma yield co-start rates of 58.25\% and 55.34\%, compared with 10.37\% under independent uniform minimum-cost selection. We find that when several starts have the same minimum cost, agents tend to choose the earliest.
\item \textbf{A two-stage method for dispersing starts with minimum-change coordination:} One-shot selection and independent ordering disperse initial starts. A task--interval min-cost flow jointly resolves remaining conflicts with the fewest proposal changes under tariff-cost and interval start limits. Relative to the original sequential replay, the two-stage method reduces co-starting from 58.25\% to 11.99\% for Qwen and from 55.34\% to 16.41\% for Gemma.
\end{enumerate}

% Section~\ref{sec:related-work} reviews related work. Section~\ref{sec:replay} presents the replay evidence and defines the mitigation requirements. Section~\ref{sec:method} develops the two-stage method, Section~\ref{sec:evaluation} evaluates its performance, and Section~\ref{sec:conclusion} concludes the paper.

\section{Related Work}\label{sec:related-work}

Our study connects three research areas: EV charging coordination, LLM-based energy scheduling, and presentation-sensitive agent decisions. These areas provide the control methods, scheduling interfaces, and behavioral evidence needed to examine how individual choices shape collective charging starts.

\subsection{EV Charging Coordination}

EV coordination uses randomized starts and distributed profile updates~\cite{turitsyn2010,gan2014}. Tariff studies and hierarchical control address grid impacts~\cite{daneshzand2023,gonzalez2024}. We hold feasible starts and costs fixed to measure additional co-starting associated with agent selection. We then resolve remaining conflicts with the fewest proposal changes under tariff budgets and interval start limits.

\subsection{LLM-Based Energy Scheduling}

LLM energy schedulers coordinate residential loads~\cite{elmakroum2026} and translate user requests into optimization problems and schedules~\cite{mongaillard2024}. Our replay supplies feasible candidates and full-session costs to isolate agents' final selections and their collective effects. This connects energy scheduling to algorithmic monoculture~\cite{kleinberg2021} by measuring co-starting among household tasks with overlapping minimum-cost options.

\subsection{Presentation Sensitivity in Agent Decisions}

Prior work documents order and token sensitivity~\cite{wei2024} and agents' responses to choice cues~\cite{cherep2026}. Chujie Zheng et al. propose inference-time correction of option-ID bias~\cite{zheng2024selectors}, while Jinquan Zheng et al. train permutation-consistent choices~\cite{zheng2026}. We examine how presentation affects collective starts among equal-cost options and use independent ordering to disperse agent choices while keeping models and costs unchanged.

Together, these connections show why individual tariff optimality must be assessed alongside collective start concentration. Our work measures this concentration and tests a mitigation method that combines local presentation with exact minimum-change coordination, linking agent choice behavior to executable schedules under explicit cost and start-count constraints.

\section{Replay Evidence and Mitigation Requirements}\label{sec:replay}

We compare agent choices with independent and common-rule selections on charging tasks to identify concentration beyond shared low-price opportunities. The result motivates the mitigation requirements defined at the end of this section.

\subsection{Tasks, Agents, and Metric}

Home charging can allow a task to be deferred during a long stay~\cite{doe2025vgi}. The Dingle Residential Energy Dataset records household mobility and charging events as timestamped rows, including start and end times, and charging energy; separate time-series records provide electricity prices~\cite{avgoloupis2026}. We use charging-event records from four households to construct a counterfactual scheduling scenario.

We construct 312 charging tasks using each session's recorded energy requirement and event interval as the replay window. Charging proceeds continuously at 7.4 kW. Candidate starts include the recorded start and subsequent half-hour boundaries that allow charging to finish within the window. We calculate each candidate's full-session cost from the energy delivered in each tariff interval, including partially used intervals.

Qwen 3.5-9B and Gemma 3-12B independently schedule these tasks through a a sequential wait/start interface. Both models use the same tasks and prompt, with temperature set to zero. The prompt asks each agent to complete charging within the task window at minimum cost. Each query provides the task constraints and all remaining candidates, including their start and finish times, total costs, and cost ranks. The agent either starts charging immediately or waits until the next candidate time. Each query uses a fresh conversation, with future candidate costs visible.

Let $\mathcal I$ denote the 312 tasks and $\mathcal K$ the date-specific 30-minute UTC intervals. We form a fixed evaluation set $\mathcal E$ containing the 103 cross-household task pairs whose feasible starts share at least one interval. These pairs can potentially co-start and are used to evaluate every policy. Let $\tau(s_i)\in\mathcal K$ denote the interval containing start $s_i$, and let $\ind\{\cdot\}$ be the indicator function. For a plan $\mathbf s=(s_i)_{i\in\mathcal I}$, the co-start rate is
\begin{equation}
R_{\mathcal E}(\mathbf s)=\frac{1}{|\mathcal E|}\sum_{(i,j)\in\mathcal E}\ind\{\tau(s_i)=\tau(s_j)\}.
\label{eq:co-start-rate}
\end{equation}
This metric gives the fraction of eligible task pairs that start in the same interval.

\subsection{Concentration Beyond the Low-Price Opportunity}

The tested agents produce additional co-starting beyond independent selection among the same minimum-cost starts. Both agents tend to select the earliest minimum-cost start.

\begin{table}[!t]
\caption{Co-start rates on the same 103 task pairs.}
\label{tab:replay-policy}
\centering\footnotesize
\begin{tabular}{p{0.66\columnwidth}r}
\toprule
Selection mechanism & Co-start rate\\
\midrule
Independent feasible choice & 5.45\%\\
Independent minimum-cost choice & 10.37\%\\
Common earliest minimum-cost choice & 58.25\%\\
Qwen replay & 58.25\%\\
Gemma replay & 55.34\%\\
\bottomrule
\end{tabular}
\end{table}

Table~\ref{tab:replay-policy} separates price attraction from final selection. Restricting independent uniform choices from feasible to minimum-cost starts raises co-starting from 5.45\% to 10.37\%. Selecting the earliest of those same optima raises it further to 58.25\%, an additional 47.88 percentage points without changing minimum tariff cost. This earliest rule matches 312 of 312 Qwen starts and 307 of 312 Gemma starts, linking the agents' concentration to a shared selection pattern.

Tied optima explain where this additional concentration arises. In 218 of 312 tasks, more than one start attains minimum cost. Table~\ref{tab:tie-strata} groups pairs by how many of their two tasks have tied optima. Neither agent adds co-starting when both tasks have unique optima. With ties in one task, both agents raise co-starting from the independent minimum-cost benchmark of 6.08\% to 35.29\%. With ties in both tasks, Qwen and Gemma reach 71.88\% and 67.19\%, respectively, versus 10.34\% under independent selection. Thus the largest excess occurs when both tasks offer equal-cost alternatives, and both agents closely follow earliest selection within these alternatives.

\begin{table}[!t]
\caption{Co-start rates by the number of tasks with tied optima.}
\label{tab:tie-strata}
\centering\footnotesize
\setlength{\tabcolsep}{2pt}
\begin{tabular*}{\columnwidth}{@{\extracolsep{\fill}}lrrrrr@{}}
\toprule
\shortstack[l]{Tasks\\with ties} & Pairs & \shortstack[r]{Independent\\minimum-cost} & \shortstack[r]{Earliest\\minimum-cost} & Qwen & Gemma\\
\midrule
Neither & 5 & 40.00\% & 40.00\% & 40.00\% & 40.00\%\\
One & 34 & 6.08\% & 35.29\% & 35.29\% & 35.29\%\\
Both & 64 & 10.34\% & 71.88\% & 71.88\% & 67.19\%\\
\bottomrule
\end{tabular*}
\end{table}

The replay identifies a shared earliest-optimum pattern that amplifies co-starting among tasks with many overlapping minimum-cost options.

\subsection{Mitigation Requirements}\label{subsec:mitigation-requirements}

We seek to reduce the co-starting observed in the replay while preserving as many agent choices as possible. Every plan must satisfy task feasibility, authorized tariff budgets, and interval start limits.

For task $i\in\mathcal I$, let $\mathcal F_i$ be its finite, nonempty set of feasible starts and $C_i(s)$ the full-session tariff cost of starting at $s\in\mathcal F_i$. Its minimum cost is $c_i^\star=\min_{s\in\mathcal F_i}C_i(s)$. An authorized additional cost $\epsilon_i\geq0$ defines the allowed set
\begin{equation}
\mathcal A_i(\epsilon_i)=\{s\in\mathcal F_i:C_i(s)\leq c_i^\star+\epsilon_i\}.
\label{eq:authorized-set}
\end{equation}
We denote the minimum-cost start set by $\mathcal M_i=\mathcal A_i(0)$, corresponding to zero additional tariff cost.

We measure intervention by the number of task proposals that change before execution. Let $s_i^A$ be task $i$'s proposed start, and let $\mathbf s^A=(s_i^A)_{i\in\mathcal I}$ collect these proposals. For a final plan $\mathbf s=(s_i)_{i\in\mathcal I}$, the number of changes is
\begin{equation}
D(\mathbf s,\mathbf s^A)=\sum_{i\in\mathcal I}\ind\{s_i\ne s_i^A\}.
\label{eq:plan-changes}
\end{equation}

Interval start limits couple the tasks' choices, so their final assignments must be considered jointly. Let $B_k\in\mathbb Z_{\geq0}$ be the maximum number of tasks allowed to start in interval $k\in\mathcal K$. For fixed proposals $\mathbf s^A$, the minimum-change assignment problem is
\begin{equation}
\reveq{
\begin{aligned}
\min_{\mathbf s}\quad&
D(\mathbf s,\mathbf s^A)\\
\mathrm{s.t.}\quad&s_i\in\mathcal A_i(\epsilon_i),\quad i\in\mathcal I,\\
&\sum_{i\in\mathcal I}\ind\{\tau(s_i)=k\}\leq B_k,\quad k\in\mathcal K.
\end{aligned}}
\label{eq:minimum-change}
\end{equation}
The co-start rate measures the concentration of the final starts, and~\eqref{eq:minimum-change} gives the fewest proposal revisions needed to satisfy the execution limits. The next section examines the observed choice pattern and develops a mitigation method under these requirements.

\begin{table*}[!t]
\caption{Co-starting and central intervention under different decision conditions. One-shot results are means and sample standard deviations over 20 rounds on the fixed task sample.}
\label{tab:method-outcome}
\centering\footnotesize
\begin{tabular*}{0.98\textwidth}{@{\extracolsep{\fill}}llcccc@{}}
\toprule
Model & Presentation & Initial co-start & \shortstack{Intervals above limit\\\ before adjustment} & Final co-start & Minimum changes\\
\midrule
Qwen & Sequential wait/start & 58.25\% & \textemdash & \textemdash & \textemdash\\
Qwen & One-shot chronological & 46.60\% $\pm$ 1.20\% & 2.85 $\pm$ 0.37 & 35.92\% $\pm$ 0.74\% & 6.80 $\pm$ 0.52\\
Qwen & One-shot shuffled & 12.38\% $\pm$ 2.13\% & 0.40 $\pm$ 0.60 & 11.99\% $\pm$ 1.92\% & 1.30 $\pm$ 0.98\\
\midrule
Gemma & Sequential wait/start & 55.34\% & \textemdash & \textemdash & \textemdash\\
Gemma & One-shot chronological & 54.37\% $\pm$ 0.00\% & 6.00 $\pm$ 0.00 & 39.81\% $\pm$ 0.00\% & 9.45 $\pm$ 0.51\\
Gemma & One-shot shuffled & 17.48\% $\pm$ 3.38\% & 1.10 $\pm$ 0.85 & 16.41\% $\pm$ 2.99\% & 4.25 $\pm$ 1.92\\
\bottomrule
\end{tabular*}
\end{table*}

\section{Two-Stage Mitigation Method}\label{sec:method}

Further analysis of the earliest-optimum pattern shows that candidate order affects agent choices. To reduce co-starting, we propose a two-stage method combining independent household presentation with centralized minimum-change adjustment.

\subsection{Identifying an Actionable Candidate-Presentation Effect}\label{subsec:order-effect}

The sequential replay places earlier times earlier in the list, so it cannot distinguish a preference for clock time from a preference for list position. We test the effect of order using one-shot selection on the same 312 tasks.

In the ordered condition, each agent sees the complete candidate list in chronological order. In the shuffled condition, a seeded permutation independently orders the entire list for each task and round. The task, candidate attributes, and one-shot prompt stay fixed. For each model and condition, we obtain fresh responses in 20 rounds.

Table~\ref{tab:method-outcome} shows that shuffling reduces first-stage co-starting from 46.60\% to 12.38\% for Qwen and from 54.37\% to 17.48\% for Gemma. The results show that the one-shot chronological condition yields lower co-start rates than the original sequential replay. Independently shuffling the candidate lists further reduces co-starting for both models.

To examine whether list position contributes to the observed order effect, we test 42 tasks with exactly two minimum-cost starts. This allows us to compare the two optimal choices directly. For each task, we construct five input pairs. We randomly choose two list positions for the optimal candidates and randomly arrange the remaining candidates. One input places the earlier optimal start first among the two; the other swaps their positions while leaving the rest of the list unchanged. Across the resulting 210 paired comparisons, Qwen switches its selected start in 192 cases (91.43\%), with both selections attaining minimum cost. Thus, changing the relative positions of equal-cost options can change the agent's selected start.

\subsection{Independent Presentation at the Household}\label{subsec:local-presentation}

For each task, the household independently shuffles the  candidate list before asking the agent to select a start. All candidate times, costs, and task constraints remain unchanged. If agents tend to select the first-listed optimum, different list orders can lead households to choose different start times. This local step requires no coordination between households.

To explain this effect, assume each agent selects the first-listed minimum-cost candidate. A uniform shuffle makes each candidate in $\mathcal M_i$ equally likely to be selected. Let $a_i(k)$ be the fraction of these candidates that fall in interval $k$. With independent shuffles for tasks in different households, their co-start probability is
\begin{equation}
\Pr\{\tau(s_i)=\tau(s_j)\}=\sum_{k\in\mathcal K}a_i(k)a_j(k).
\label{eq:independent-collision}
\end{equation}
For two tasks with identical sets of $m$ optimal candidates, each in a different interval, this probability is $1/m$, compared with 1 under common earliest selection or a shared random order. Independent presentation therefore disperses a shared first-listed preference. Section~\ref{sec:evaluation} evaluates the method using actual agent responses.

\subsection{Exact Central Execution Adjustment}\label{subsec:central-repair}

Given the starts proposed by the household stage, the coordinator solves~\eqref{eq:minimum-change} to satisfy the execution constraints with the fewest changes.

We construct a source--task--interval--sink network. Each source-to-task arc has capacity one and cost zero. Each authorized candidate $s\in\mathcal A_i(\epsilon_i)$ gives an arc from task $i$ to interval $\tau(s)$ with capacity one and cost $\ind\{s\ne s_i^A\}$. Thus retaining a proposal costs zero and changing it costs one. The arc from interval $k$ to the sink has capacity $B_k$ and cost zero. We seek a minimum-cost integral flow of value $|\mathcal I|$.

\begin{proposition}[Minimum-change coordination]\label{prop:minimum-change-flow}
With one start per task, integer interval capacities, and interval start limits as the only cross-task constraints, an integral minimum-cost flow of value $|\mathcal I|$ solves~\eqref{eq:minimum-change} exactly.
\end{proposition}

\begin{proof}
An integral flow of value $|\mathcal I|$ saturates every source-to-task arc and selects exactly one authorized start per task. Interval-to-sink capacities enforce the start limits, and the flow cost equals $D(\mathbf s,\mathbf s^A)$. Conversely, every feasible plan defines a flow of that value and cost. Integer capacities ensure that an integral minimum-cost flow exists whenever full flow is feasible. Choosing such a flow therefore gives the fewest changed proposals.
\end{proof}

Our Python implementation returns a schedule after checking that every task has an authorized start and every interval meets its limit. If maximum flow is below $|\mathcal I|$, the coordinator reports infeasibility.

\section{Evaluation}\label{sec:evaluation}

We evaluate the two-stage method by comparing initial co-starting, final co-starting, and plan changes under chronological and independent shuffling presentation. Local ordering reduces co-starting and the number of intervals above the start limit, while central adjustment enforces tariff-cost and start-count constraints with the fewest proposal changes.

We evaluate our framework 20 rounds per model and the presentation condition are introduced in Section~\ref{subsec:order-effect}. Each round includes all 312 tasks, and co-starting is measured on the fixed set of 103 pairs. Central adjustment preserves each task's minimum tariff cost ($\epsilon_i=0$) and permits at most two new charging starts per 30-minute interval ($B_k=2$). Previously started EVs may continue charging. Table~\ref{tab:method-outcome} reports means and sample standard deviations across these rounds on the fixed task sample. The sequential wait/start rows reproduce the original replay results from Table~\ref{tab:replay-policy}.

Averaging the reported means equally across Qwen and Gemma, independent ordering lowers initial co-starting from 50.49\% to 14.93\%. The mean number of intervals exceeding the two-start limit falls from 4.43 to 0.75.

Central adjustment satisfies the tariff-cost and start-count constraints with the fewest proposal changes. Averaged equally across the two models, final co-starting is 14.20\% under shuffled presentation, compared with 37.87\% under ordered presentation. The corresponding mean numbers of changes are 2.78 and 8.13.

Local presentation produces more dispersed proposals with fewer start-limit violations. Central adjustment then enforces the execution constraints with fewer changes. Together, the two stages reduce start concentration while preserving more agent decisions.

\section{Conclusion}\label{sec:conclusion}

The tested LLM scheduling agents produce additional co-starting beyond independent minimum-cost selection, tending to choose the earliest start when several options have equal minimum cost. Candidate-order sensitivity provides a way to disperse these choices without directly overriding agent decisions. Our two-stage method combines independent household ordering with exact minimum-change coordination to enforce tariff-cost and interval start limits. Relative to the original sequential wait/start replay, the two-stage method reduces co-starting from 58.25\% to 11.99\% for Qwen and from 55.34\% to 16.41\% for Gemma. Compared with one-shot chronological condition, independent shuffling reduces mean central changes from 6.80 to 1.30 for Qwen and from 9.45 to 4.25 for Gemma. Local dispersion therefore reduces both concentration and the intervention needed for compliant execution. Future work will evaluate broader household populations and assess the resulting effects on feeder operation.


\begin{thebibliography}{99}
\bibitem{muratori2018} M. Muratori, ``Impact of uncoordinated plug-in electric vehicle charging on residential power demand,'' \emph{Nat. Energy}, vol. 3, pp. 193--201, 2018, doi: 10.1038/s41560-017-0074-z.
\bibitem{unterluggauer2022} T. Unterluggauer et al., ``Impact of electric vehicle charging synchronization on the urban medium voltage power distribution network of Frederiksberg,'' \emph{World Electr. Veh. J.}, vol. 13, no. 10, 2022, Art. no. 182, doi: 10.3390/wevj13100182.
\bibitem{roozbehani2012} M. Roozbehani, M. A. Dahleh, and S. K. Mitter, ``Volatility of power grids under real-time pricing,'' \emph{IEEE Trans. Power Syst.}, vol. 27, no. 4, pp. 1926--1940, Nov. 2012, doi: 10.1109/TPWRS.2012.2195037.
\bibitem{daneshzand2023} F. Daneshzand et al., ``EV smart charging: How tariff selection influences grid stress and carbon reduction,'' \emph{Appl. Energy}, vol. 348, 2023, Art. no. 121482, doi: 10.1016/j.apenergy.2023.121482.
\bibitem{turitsyn2010} K. Turitsyn et al., ``Robust broadcast-communication control of electric vehicle charging,'' in \emph{Proc. 1st IEEE Int. Conf. Smart Grid Commun. (SmartGridComm)}, 2010, pp. 203--207, doi: 10.1109/SMARTGRID.2010.5622044.
\bibitem{gan2014} L. Gan, U. Topcu, and S. H. Low, ``Distributed load balancing with nonconvex constraints: A randomized algorithm with application to electric vehicle charging scheduling,'' 2014, arXiv:1401.7604.
\bibitem{gonzalez2024} A. González-Garrido et al., ``Hierarchical control for collaborative electric vehicle charging to alleviate network congestion and enhance EV hosting in constrained distribution networks,'' \emph{Renew. Energy}, vol. 230, Sep. 2024, Art. no. 120823, doi: 10.1016/j.renene.2024.120823.
\bibitem{elmakroum2026} R. El Makroum, S. Zwickl-Bernhard, and L. Kranzl, ``Agentic AI home energy management system: A large language model framework for residential load scheduling,'' \emph{Results Eng.}, vol. 29, 2026, Art. no. 109857, doi: 10.1016/j.rineng.2026.109857.
\bibitem{qwen35model} Qwen Team, ``Qwen3.5-9B model card,'' Hugging Face, 2026. Accessed: Nov. 4, 2026. [Online]. Available: \url{https://huggingface.co/Qwen/Qwen3.5-9B}
\bibitem{gemma3report} Gemma Team, ``Gemma 3 technical report,'' 2025, arXiv:2503.19786.
\bibitem{mongaillard2024} T. Mongaillard et al., ``Large language models for power scheduling: A user-centric approach,'' in \emph{Proc. Int. Symp. Model. Optim. Mobile Ad Hoc Wireless Netw. (WiOpt)}, 2024, pp. 136--143. [Online]. Available: \url{https://dl.ifip.org/db/conf/wiopt2024/wiopt2024/1571044265.pdf}
\bibitem{kleinberg2021} J. Kleinberg and M. Raghavan, ``Algorithmic monoculture and social welfare,'' \emph{Proc. Natl. Acad. Sci. U.S.A.}, vol. 118, no. 22, 2021, Art. no. e2018340118, doi: 10.1073/pnas.2018340118.
\bibitem{wei2024} S.-L. Wei et al., ``Unveiling selection biases: Exploring order and token sensitivity in large language models,'' in \emph{Findings Assoc. Comput. Linguistics: ACL}, Aug. 2024, pp. 5598--5621, doi: 10.18653/v1/2024.findings-acl.333.
\bibitem{cherep2026} M. Cherep, P. Maes, and N. Singh, ``AI agents are sensitive to nudges,'' \emph{Proc. Natl. Acad. Sci. U.S.A.}, vol. 123, no. 25, Jun. 2026, Art. no. e2537030123, doi: 10.1073/pnas.2537030123.
\bibitem{zheng2024selectors} C. Zheng et al., ``Large language models are not robust multiple choice selectors,'' in \emph{Proc. Int. Conf. Learn. Represent. (ICLR)}, 2024. [Online]. Available: \url{https://proceedings.iclr.cc/paper_files/paper/2024/hash/54dd9e0cff6d9214e20d97eb2a3bae49-Abstract-Conference.html}
\bibitem{zheng2026} J. Zheng et al., ``Mitigating selection bias in large language models via permutation-aware GRPO,'' in \emph{Proc. 64th Annu. Meeting Assoc. Comput. Linguistics (ACL)}, vol. 1, Jul. 2026, pp. 35125--35143, doi: 10.18653/v1/2026.acl-long.1621.
\bibitem{doe2025vgi} U.S. Department of Energy, ``Vehicles-to-Grid Integration Assessment Report,'' Washington, DC, USA, Jan. 2025. [Online]. Available: \url{https://www.energy.gov/sites/default/files/2025-01/Vehicle_Grid_Integration_Asseessment_Report_01162025.pdf}
\bibitem{avgoloupis2026} D. Avgoloupis et al., ``Residential energy dataset with electric vehicles, photovoltaic generation and tariff variability in Ireland,'' \emph{Sci. Data}, vol. 13, Apr. 2026, Art. no. 834, doi: 10.1038/s41597-026-07186-3.
\end{thebibliography}
\end{document}